\documentclass{article}

\usepackage{microtype}
\usepackage{graphicx}
\usepackage{subcaption}
\usepackage{booktabs}
\usepackage{hyperref}

\usepackage[preprint]{icml2026}

\usepackage{amsmath}
\usepackage{amssymb}
\usepackage{mathtools}
\usepackage{amsthm}
\usepackage[capitalize,noabbrev]{cleveref}
\usepackage{tikz}
\usetikzlibrary{positioning,shapes.geometric,shadows,arrows.meta}
\usepackage{algorithm}
\usepackage{algorithmic}

\theoremstyle{plain}
\newtheorem{proposition}{Proposition}
\newtheorem{lemma}{Lemma}
\theoremstyle{remark}
\newtheorem{remark}{Remark}

\icmltitlerunning{MinCPSD: Contrastive OPSD via Black-Box Failure Diagnosis}

\begin{document}

\twocolumn[
  \icmltitle{MinCPSD: Contrastive On-Policy Self-Distillation for Thinking Models via Black-Box Failure Diagnosis}

  \icmlsetsymbol{equal}{*}

  \begin{icmlauthorlist}
    \icmlauthor{Jiahui Li}{equal,aff}
    \icmlauthor{Chenxu Zhang}{equal,icl}
    \icmlauthor{Jin Lu}{aff}
    \icmlauthor{Fei Dou}{aff}
  \end{icmlauthorlist}

  \icmlaffiliation{aff}{University of Georgia}
  \icmlaffiliation{icl}{Imperial College London}

  \icmlcorrespondingauthor{Jiahui Li}{jl57095@uga.edu}

  \icmlkeywords{distillation, reasoning models, on-policy distillation}

  \vskip 0.3in
]

\printAffiliationsAndNotice{\icmlEqualContribution}

\begin{abstract}
The strongest reasoning models are served as black boxes that expose neither
token probabilities nor their chains of thought, so distilling them usually
means fine-tuning a student on text it did not generate. For a student that
already thinks step by step, off-policy imitation disrupts its reasoning
process, whereas on-policy self-distillation (OPSD) conditions on a full solution
that lies far from the student's own failed attempt. We
propose MinCPSD, which turns the black-box teacher into a trajectory-level
diagnostician. Reading a failed student chain, the teacher locates where
reasoning derails---the earliest wrong step for a calculation error, or the
earliest commitment to a dead-end approach for an approach error---and writes
a few sentences of non-spoiling guidance. A frozen copy of the student
conditioned on this guidance, calibrated against a same-problem placebo note
to strip prompt-induced shifts, serves as the self-teacher on unguided
rollouts. On AIME and HMMT problems where Qwen3-4B with thinking fails all
four unforced runs, one round raises pass@4 from $2$ (via forced answering)
to $13$ of $41$ ($6$ to $14$ for Qwen3-8B), while SFT collapses and
full-solution OPSD reaches $5$ and $11$ of $41$; further rounds reach up to
$17$ and $20$ of $41$, and MinCPSD leads in three of four LiveCodeBench
settings. Code: \href{https://github.com/jimmylihui/MinCPSD}{\texttt{github.com/jimmylihui/MinCPSD}}.
\end{abstract}

\section{Introduction}

Model distillation transfers a frontier \emph{teacher}'s capabilities into a
smaller \emph{student}~\citep{hinton2015distilling}. With \emph{white-box}
access to logits or hidden states, the student can match next-token
distributions~\citep{sanh2019distilbert,jiao2019tinybert,ko2024distillm}
and train \emph{on-policy} on its own rollouts, removing exposure
bias~\citep{agarwal2023gkd,gu2023minillm}.

\emph{Black-box} distillation, the only regime for the strongest proprietary
reasoning models, offers only a text interface and conceals the teacher's
chain of thought. Standard approaches fine-tune on teacher-written answers
and rationales~\citep{ho2022reasoning,magister2022teaching,shridhar2022distilling,hsieh2023distilling,li2023scotd,jiang2023lion},
while recent work brings student rollouts into the
loop~\citep{yang2024supercorrect,yan2026dasd,mahdavi2026splice,hong2026ropd}.
A confound runs through much of this literature: the student is a
\emph{non-thinking} model, either a T5 or GPT-2
backbone~\citep{ho2022reasoning,magister2022teaching,hsieh2023distilling,li2023scotd}
or a reasoning model evaluated with thinking disabled~\citep{hong2026ropd}.
Training such a student changes both \emph{what} it knows and \emph{whether}
it reasons step by step. We remove this confound by using a \emph{thinking}
student that writes explicit chains of thought before and after training, so
gains reflect reasoning substance rather than format elicitation.

\begin{figure}[t]
\centering
\includegraphics[width=\linewidth]{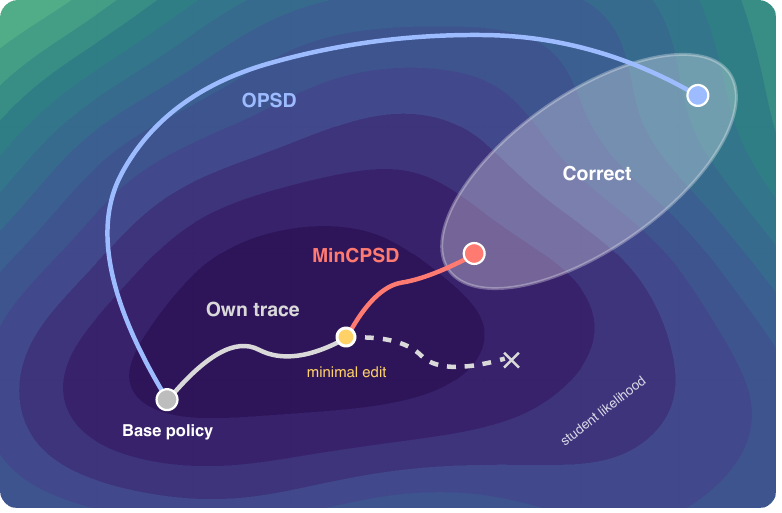}
\caption{Contours show the likelihood of a trace under the base model. OPSD
targets a distant correct trace, while MinCPSD edits one step of the
model's own failed trace.}
\label{fig:landscape}
\end{figure}

Distilling a model that already thinks breaks standard recipes. Off-policy
supervised fine-tuning (SFT) forces the student's exploratory chains into
concise teacher-style summaries, eroding its reasoning habit even on problems
it already solves. To recover token-level supervision without white-box
access, one can build on on-policy self-distillation
(OPSD)~\citep{zhao2026opsd}, a form of context
distillation~\citep{snell2022context} where a frozen copy of the student
conditioned on privileged text (typically a full solution) acts as a
self-teacher on student rollouts. Yet in OPSD and its
variants~\citep{zhao2026psopsd,tian2026selfteacher,ichihara2026op2sd,zhang2026privileged,guo2026cgtr},
this context is static and problem-level, ignoring where the student fails.
Moreover, a full solution targets a trace far from the student's own failed
attempt (\cref{fig:landscape}), and a self-teacher that reads it may cite it.

We connect black-box distillation and OPSD via \textbf{MinCPSD}
(\emph{Minimal Contrastive OPSD}), making the closed teacher a
trajectory-level diagnostician. On a failed chain, the teacher locates where
reasoning derails and writes a few sentences of non-spoiling \emph{guidance}:
a \emph{corrective belief} at the earliest wrong step for a \emph{calculation
error}, or the missing \emph{key idea}
at the earliest strategic commitment for an \emph{approach error}. After verifying that the base model can act on
this guidance, we form a \emph{calibrated self-teacher} by contrasting the
guidance-conditioned base model against a same-problem \emph{placebo} note
along the student's mistaken direction, isolating the semantic tilt while
stripping generic prompt-induced drift.

Our contributions are as follows.
\begin{enumerate}
\setlength{\itemsep}{0pt}\setlength{\parskip}{0pt}\setlength{\parsep}{0pt}
\item We propose MinCPSD, where the black-box teacher only diagnoses a failed
chain and a placebo-calibrated self-teacher provides token-level targets.
\item We show that distillation helps when the logit
tilt correlates positively with the student's advantage, motivating adherence
checking and the placebo, and test this condition pointwise and end-to-end.
\item With thinking-enabled Qwen3-4B and Qwen3-8B \citep{yang2025qwen3} and
GPT-6 Luna \citep{openai2026luna}, MinCPSD avoids SFT's collapse and lifts
hard-set pass@4 on AIME and HMMT from $2$ to $13$ of $41$ ($6$ to $14$ for
Qwen3-8B), vs.\ $5$ and $11$ for OPSD, reaching $17$ and $20$ in three
rounds and leading in three of four LiveCodeBench settings.
\end{enumerate}

\begin{figure*}[t]
\centering
\includegraphics[width=\textwidth]{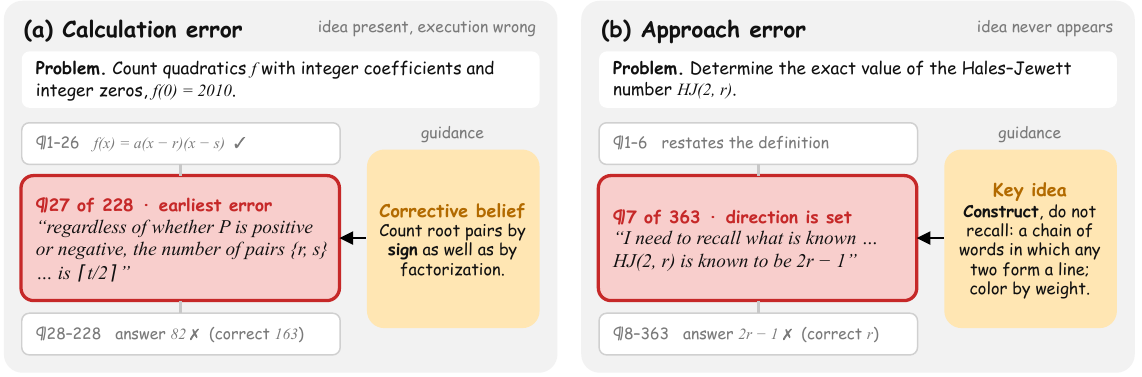}
\caption{The two types of error, each on a problem from our set. Quoted text is
  from the student's chain of thought, and \P\ numbers its paragraphs.
  \textbf{(a)}~The student reaches the right reduction and then asserts a wrong
  counting rule; the teacher locates this earliest error and writes a corrective
  belief for it. \textbf{(b)}~The idea the solution depends on never appears; the
  teacher locates the paragraph where the student commits to a direction, here
  recalling a formula, and writes the key idea. The guidance is condensed
  from the teacher's text and contains no intermediate value or answer.}
\label{fig:cases}
\end{figure*}

\section{Related Work}

\paragraph{Black-box distillation.}
With only a text interface to the teacher, standard recipes fine-tune on
teacher-written answers and
rationales~\citep{ho2022reasoning,magister2022teaching,shridhar2022distilling,hsieh2023distilling,li2023scotd},
synthesize hard examples~\citep{jiang2023lion}, supply thought templates and
corrections~\citep{yang2024supercorrect}, or reconstruct step-level
explanations~\citep{yu2026stepwise}---all supervising on text the student did
not generate. Closer to on-policy learning, \citet{yan2026dasd} continue
student rollouts with the teacher, and \citet{mahdavi2026splice} splice a
reference-derived hint at a trace's last verified step. Logit-free on-policy
signals include rubric rewards~\citep{hong2026ropd}, chunk-level semantic
comparison~\citep{zhou2026omniopd}, and adversarial
alignment~\citep{wang2026prism}. In MinCPSD, teacher text is neither an
imitation target nor a reward: it is a short, trajectory-diagnosed note
conditioning the student's base model to supply token-level targets.

\paragraph{On-policy self-distillation.}
On-policy distillation removes train--inference mismatch via token-level
supervision on student rollouts, normally requiring a white-box
teacher~\citep{agarwal2023gkd,gu2023minillm}. OPSD uses one model as teacher
and student, giving the teacher privileged context such as a reference
solution~\citep{zhao2026opsd,penaloza2026pidistill,snell2022context}.
Abstract structure~\citep{zhao2026psopsd} or strategy
names~\citep{tian2026selfteacher} can match full solutions, with gains driven
largely by context-induced behavior~\citep{ichihara2026op2sd,zhang2026privileged}.
Known pitfalls include cue leakage~\citep{yang2026rlsd}, teacher
drift~\citep{he2026calopd}, and loose coupling~\citep{guo2026cgtr}; see
\citet{robert2026review}. With thinking enabled, OPSD compresses reasoning
the model can execute but struggles to repair what it
cannot~\citep{kim2026hindsight}; \citet{maniparambil2026critique} add rollout
critiques and \citet{he2026sdzero} distill a reviser into the generator.

Two methods contrast teacher contexts. RLCSD~\citep{pan2026rlcsd} subtracts
teacher log-probabilities under failed sibling rollouts from those under a
reference to modulate a scalar RL advantage, while Purified
OPSD~\citep{shen2026purified} subtracts a solution-only probe akin to
contrastive decoding~\citep{li2023contrastive,sanchez2023cfg,shi2023cad}.
Neither isolates generic ``note-in-prompt'' drift on the same problem: a
solution-only probe omits $x$ and relies on a full solution, while sibling
rollouts change the entire prefix. Our placebo $g'$ holds $x$, template $\tau$,
and format fixed while reversing only the diagnostic direction
(\cref{app:pointwise}), and is authored by a stronger closed teacher tailored
to the failure mode.

\section{Method}
\label{sec:method}

We first analyze how a thinking student fails on hard mathematical problems
(\cref{sec:error-analysis}), then formalize how trajectory-targeted guidance
and placebo calibration define our self-teacher (\cref{sec:method-definition}),
present the three-stage pipeline (\cref{sec:framework}), and characterize when
distillation helps (\cref{sec:analysis}).

\subsection{Error Analysis}
\label{sec:error-analysis}

We collect 140 problems that Qwen3-4B with thinking enabled fails in all of
four independent runs: 70 from past AIME competitions and 70 from
DeepMath~\citep{he2025deepmath}. We require four failures because a problem
solved at least once already gives reinforcement learning with verifiable
rewards a non-zero signal without an external
teacher~\citep{shao2024deepseekmath}, whereas a consistently unsolved problem
gives none. The student's chains of thought on these problems show two
recurring error types (\cref{fig:cases}).

In a \emph{calculation error}, the key idea of the solution is present and
the line of attack is viable, but execution goes astray: the student
introduces a false claim or an unjustified assumption and builds on it, or
less often slips in algebra or counting. In \cref{fig:cases}a the student
correctly reduces the count of quadratics with integer roots and $f(0)=2010$
to counting unordered root pairs with a fixed product, then applies a
counting formula that ignores the signs of the roots. A calculation error has
a well-defined first point of failure, and the prefix before it remains
valid.

In an \emph{approach error}, the key idea never becomes the active line of
reasoning: it either never appears or is mentioned and then abandoned.
Individual steps may be locally valid without advancing toward a solution, so
no single faulty step can be isolated. In \cref{fig:cases}b the solution to
the Hales--Jewett number $HJ(2,r)$ constructs $r+1$ words in dimension $r$ of
which every pair forms a combinatorial line; the student instead works with a
flawed notion of a combinatorial line, tests small cases, and outputs a
recalled value. What can be located is the earliest
commitment to that line of attack.

To classify a problem, the teacher receives the reference solution and the
student's chain of thought, states the key idea of the solution, and decides
whether it appears in the chain; the failure is an approach error if the idea
is absent or abandoned and a calculation error otherwise. Of the 140
problems, 65 (46\%) are calculation errors and 75 (54\%) are approach errors
(key idea absent in 62, abandoned in 13), with similar rates in the two
sources (34 of 70 AIME and 31 of 70 DeepMath problems are calculation
errors). Approach errors are thus the majority, and a method that only
repairs the first wrong step---without supplying the missing strategic insight
at the initial commitment---leaves over half of these failures unresolved.

\subsection{Method Definition}
\label{sec:method-definition}

\paragraph{Setting.}
Let $x$ denote a problem paired with a reference solution $s^\star$, and
let $\pi_\theta(y \mid c)$ denote an autoregressive reasoning student model
that, given context $c$, generates a chain of thought followed by an
answer, $y=(y_1,\dots,y_T)$. We let $\theta_0$ denote the frozen base
model parameters and $\theta$ denote the trainable student parameters,
initialized at $\theta=\theta_0$. The teacher $\mathcal{T}$ is a text-only
black box that exposes neither output distributions nor its own reasoning
trace. In standard on-policy self-distillation (OPSD)~\citep{zhao2026opsd},
conditioning the base model on privileged problem information $r$ forms a
\emph{self-teacher} $\pi_{\theta_0}(\cdot \mid x, r)$, and the student
$\pi_\theta(\cdot \mid x)$ is trained to match this self-teacher on the
student's own rollouts, typically setting $r=s^\star$ from the dataset. Our
approach preserves this self-teacher structure while replacing static
dataset-level $r$ with targeted guidance authored by $\mathcal{T}$ after
inspecting the student's failure.

\paragraph{Trajectory-targeted guidance.}
Let $\hat y \sim \pi_{\theta_0}(\cdot \mid x)$ be a failed base-model rollout
partitioned into paragraphs $\hat y = (p_1,\dots,p_n)$. The teacher first
classifies the failure mode,
$e = \mathcal{T}_{\mathrm{type}}(x, s^\star, \hat y) \in
\{\textsc{calc}, \textsc{appr}\}$, by articulating the key idea of $s^\star$
and assessing whether it appears in $\hat y$ (\cref{sec:error-analysis}). It
then outputs a localization index and guidance text,
\begin{equation}
  (k, g) = \mathcal{T}_{e}(x, s^\star, \hat y), \qquad 1 \le k \le n ,
  \label{eq:guidance}
\end{equation}
where for $e=\textsc{calc}$, $k$ is the earliest paragraph containing an
error and $g$ states a corrective belief for that step; for $e=\textsc{appr}$,
$k$ is the earliest paragraph where the strategic direction is committed and
$g$ states the missing key idea. In both cases, $g$ is a concise declarative
statement subject to three constraints: it performs no calculations, states
no intermediate values, and reveals no final answer. Rather than splicing
$g$ mid-trace---which requires matching arbitrary prefixes at training
time---we attach $g$ via a template $c_g = \tau(x, g)$ preceding the problem
instruction. Locating $k$ anchors $g$ to the exact decision or error state
instead of generic advice, while prefix conditioning with contrastive
calibration (below) keeps shared valid prefixes nearly neutral and
concentrates the target shift around the divergence.

\paragraph{Guidance refinement.}
Guidance is effective only if the base model can act on it. We draw $m$
rollouts from the guided base model,
$y^{(1)},\dots,y^{(m)} \sim \pi_{\theta_0}(\cdot \mid c_g)$, and the teacher
labels each chain of thought as \emph{following} $g$, \emph{partially
following} it, or \emph{not following} it. Whenever no rollout follows $g$
at least partially, the teacher revises it under the same non-spoiling
constraints:
\begin{equation}
  g \leftarrow \mathcal{T}_{\mathrm{rev}}\bigl(x, s^\star, g,
  y^{(1)},\dots,y^{(m)}\bigr),
  \label{eq:refine}
\end{equation}
repeating until at least one rollout follows $g$ or a revision budget $K$
is reached.

\paragraph{Contrastive placebo calibration and distillation objective.}
Placing \emph{any} note in context alters next-token probabilities, adding
meta-commentary (e.g., citing ``the note'') and problem-agnostic drift
(\cref{app:pointwise}). To isolate only the shift due to $g$, we pair each
problem with a same-problem \emph{placebo} $g'$ written by $\mathcal{T}$ in
the form of $g$ along the mistaken direction of $\hat y$. With
$c_{g'} = \tau(x, g')$, the \emph{calibrated self-teacher} is
\begin{equation}
  q_g(v \mid y_{<t}) \;\propto\; \pi_{\theta_0}(v \mid x, y_{<t})\,
  \frac{\pi_{\theta_0}(v \mid c_g, y_{<t})}
       {\pi_{\theta_0}(v \mid c_{g'}, y_{<t})},
  \label{eq:calibrated}
\end{equation}
normalized over the vocabulary directly without extra tail-truncation or
scaling hyperparameters. In log space, $q_g$ shifts the unguided base model
by the difference between its guided and placebo log-probabilities: prompt
and template artifacts cancel, while tokens promoted by the mistaken
direction are downweighted. For an unguided student rollout
$y \sim \pi_\theta(\cdot \mid x)$, we minimize the token-averaged reverse
Kullback--Leibler divergence
\begin{equation}
  \begin{split}
  \ell(\theta; x, g, y) = \frac{1}{T}\sum_{t=1}^{T}
  D_{\mathrm{KL}}\Bigl(&\pi_\theta(\cdot \mid x, y_{<t}) \,\Big\|\\
  &q_g(\cdot \mid y_{<t})\Bigr),
  \end{split}
  \label{eq:token-loss}
\end{equation}
yielding the expected objective over a dataset $\mathcal{D}$ of accepted
problem--guidance pairs:
\begin{equation}
  \mathcal{L}(\theta) = \mathbb{E}_{(x,g)\sim\mathcal{D}}\;
  \mathbb{E}_{y \sim \pi_\theta(\cdot \mid x)}
  \bigl[\ell(\theta; x, g, y)\bigr].
  \label{eq:objective}
\end{equation}
The sum in \cref{eq:token-loss} spans both the chain of thought and the final
answer. Rollouts are sampled from $\pi_\theta$ once per epoch and reused within it,
with
no gradient through sampling or the frozen self-teacher. Because the three
terms in \cref{eq:calibrated} share the prefix $y_{<t}$ and differ only in
the initial prompt, evaluating $q_g$ takes three frozen forward passes.

\paragraph{Why the distillation is minimal.}
The closed teacher enters \cref{eq:objective} only via $g$ and $g'$---a few sentences each
per problem---supplying no token targets, scalar rewards, or solution text to
imitate. All dense supervision comes from $\theta_0$; at the optimum, the
unguided student matches the calibrated self-teacher without seeing $g$. We
call this MinCPSD.

\begin{figure*}[t]
\centering
\includegraphics[width=\textwidth]{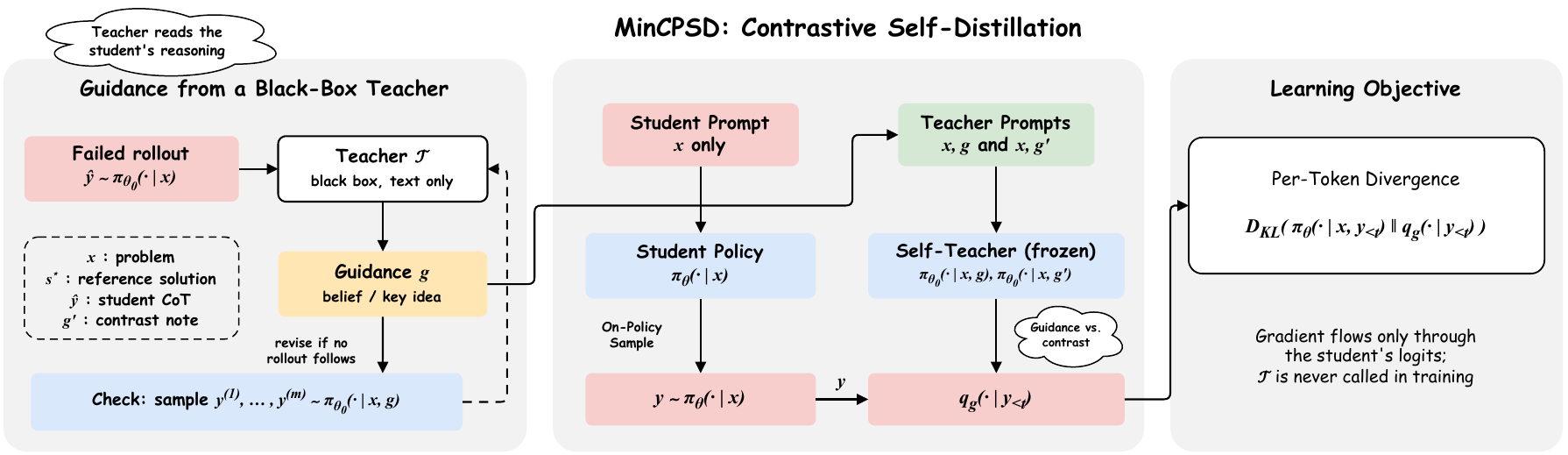}
\caption{Overview of MinCPSD. \textbf{Left:} the base student fails on problem
  $x$; the black-box teacher $\mathcal{T}$ reads the failed chain of thought $\hat y$
  together with a reference solution $s^\star$ and writes the guidance $g$, a corrective
  belief for a calculation error or the key idea for an approach error. The base model
  is then sampled $m$ times with $g$ in its prompt, and $g$ is revised whenever no
  rollout follows it at least partially. \textbf{Middle:} as in on-policy
  self-distillation~\citep{zhao2026opsd}, one model plays two roles: the student sees
  only $x$ and samples its own rollout $y$, and the frozen base model is evaluated
  on that rollout with $g$ and with a placebo $g'$, a wrong-direction note for the same problem,
  in its prompt; together they give the calibrated self-teacher $q_g$
  of \cref{eq:calibrated}. \textbf{Right:} the student is trained to minimise the
  per-token divergence from $q_g$; the black-box teacher is not called during
  training.}
\label{fig:framework}
\end{figure*}

\subsection{Three-Stage Pipeline}
\label{sec:framework}

\Cref{fig:framework} illustrates how these components operate together, and
\cref{alg:framework} formalizes the multi-round pipeline across three stages,
querying the black-box teacher only in the first two.

\paragraph{Stage 1: Diagnose.}
We run the current base model $m$ times on each training problem and retain
those not solved in all $m$ attempts. For each such problem, $\mathcal{T}$
inspects one failed chain $\hat y$ alongside $s^\star$, classifies the
failure as a calculation or approach error (\cref{sec:error-analysis}),
locates the target paragraph $k$, and produces $g$ via \cref{eq:guidance}.
Rather than solving the problem on the student's behalf, $\mathcal{T}$ acts
strictly as a reader and diagnostician of the student's reasoning.

\paragraph{Stage 2: Refine and pair with a placebo.}
Because usability cannot be judged from $g$ alone, we close the loop through
the base model (\cref{eq:refine}). When no guided rollout follows $g$ even
partially, $\mathcal{T}$ inspects all $m$ final answers and a failed chain,
diagnoses why $g$ failed (not understood, not adopted, or insufficient), and
rewrites $g$. Acceptance uses \emph{reasoning adherence} rather than
final-answer correctness: on multi-bottleneck problems, a rollout adopting
$g$ before failing later still gives a valid local signal, whereas demanding
final-answer success would force $\mathcal{T}$ to over-specify the solution
(and solving $x$ while ignoring $g$ gives no signal for $q_g$). Problems
unaccepted after $K$ revisions are discarded; accepted ones are paired with
the placebo $g'$.

\paragraph{Stage 3: Distill (and iterate).}
Accepted triples $(x,g,g')$ form $\mathcal{D}$, and the student trains on
unguided rollouts under \cref{eq:objective} with $\mathcal{T}$ offline and
guidance withheld at training and test time. Across rounds $r=1,\dots,R$,
$\pi_{\theta_{r-1}}$ replaces $\pi_{\theta_0}$ both as the model diagnosed
on remaining failures and as the frozen model in $q_g$, targeting downstream
obstacles exposed once earlier ones are resolved.

\begin{algorithm}[t]
\caption{MinCPSD: contrastive guidance distillation from a black-box teacher}
\label{alg:framework}
\begin{algorithmic}[1]
\REQUIRE problems with reference solutions $\{(x,s^\star)\}$; base model
  $\pi_{\theta_0}$; black-box teacher $\mathcal{T}$; rollouts per problem $m$;
  maximum revisions $K$; distillation rounds $R$
\FOR{$r=1,\dots,R$}
  \STATE $\mathcal{D}\leftarrow\emptyset$
  \FOR{each problem $x$ that $\pi_{\theta_{r-1}}(\cdot\mid x)$ does not solve in all $m$ runs}
    \STATE $\hat y \leftarrow$ a failed rollout of $\pi_{\theta_{r-1}}(\cdot\mid x)$
    \STATE $e \leftarrow \mathcal{T}_{\mathrm{type}}(x,s^\star,\hat y)$;\quad
           $(k,g)\leftarrow\mathcal{T}_e(x,s^\star,\hat y)$
    \FOR{revision $=1,\dots,K$}
      \STATE sample $y^{(1)},\dots,y^{(m)}\sim\pi_{\theta_{r-1}}(\cdot\mid c_g)$
      \STATE teacher labels each $y^{(i)}$: follows, partially follows, or does not follow $g$
      \IF{some $y^{(i)}$ follows $g$ at least partially}
        \STATE $g'\leftarrow\mathcal{T}_{\mathrm{con}}(x,\hat y,g)$, a note of the form of $g$ along the mistaken direction of $\hat y$
        \STATE add $(x,g,g')$ to $\mathcal{D}$; \textbf{break}
      \ENDIF
      \STATE $g\leftarrow\mathcal{T}_{\mathrm{rev}}(x,s^\star,g,y^{(1)},\dots,y^{(m)})$
    \ENDFOR
  \ENDFOR
  \STATE $\theta\leftarrow\theta_{r-1}$
  \FOR{each epoch}
    \STATE sample one rollout $y\sim\pi_\theta(\cdot\mid x)$ for every $(x,g,g')\in\mathcal{D}$
    \STATE at every prefix $y_{<t}$:\; $q\propto\pi_{\theta_{r-1}}(\cdot\mid x)\,\pi_{\theta_{r-1}}(\cdot\mid c_g)\,/\,\pi_{\theta_{r-1}}(\cdot\mid c_{g'})$
    \STATE update $\theta$ to reduce the token mean of $D_{\mathrm{KL}}(\pi_\theta\,\|\,q)$
  \ENDFOR
  \STATE $\theta_r\leftarrow\theta$
\ENDFOR
\STATE \textbf{return} $\pi_{\theta_R}$
\end{algorithmic}
\end{algorithm}

\subsection{Theoretical Analysis}
\label{sec:analysis}

The self-teacher is only the base model conditioned on a few extra sentences,
not a stronger model, so matching it need not help. We characterize when
distillation raises the unguided student's success probability
$J(\theta)=\mathbb{E}_{y\sim\pi_\theta(\cdot\mid x)}[R(y)]$, where
$R(y)\in\{0,1\}$ indicates a correct answer for a fixed problem $x$ and
guidance $g$. For any prefix $h=y_{<t}$, write
$\pi(\cdot\mid h)=\pi_\theta(\cdot\mid x,h)$ and
$q(\cdot\mid h)=q_g(\cdot\mid h)$ for the calibrated self-teacher of
\cref{eq:calibrated}, and define
\begin{align}
  \Delta_h(v) &= \log q(v\mid h)-\log\pi(v\mid h), \label{eq:tilt}\\
  A_h(v) &= Q_h(v)-\textstyle\sum_{u}\pi(u\mid h)\,Q_h(u), \label{eq:adv}
\end{align}
where $Q_h(v)$ is the probability that the unguided student, continuing from
prefix $h$ followed by token $v$, obtains a correct answer. Here $\Delta_h$
measures the \emph{tilt} induced by the guidance, and $A_h$ is the student's
own advantage under its current policy. At $\theta=\theta_0$, $\Delta_h$
equals (up to an additive constant) the log-ratio of the base model with $g$
and with the placebo $g'$ in its context. Let $d(h)$ denote the probability
that an unguided student rollout visits prefix $h$. Adopting a standard
tabular-softmax idealization (\cref{app:setup}) that treats prefix logits
$z_h$ as free parameters, we obtain three statements about this
idealized update. The implementation shares LoRA parameters across prefixes and
uses AdamW (\cref{app:exp-details}), so they explain the local direction of
training rather than guarantee it.

\begin{proposition}[First-order effect of distillation]
\label{prop:first-order}
Consider a distillation update shifting the student's logits toward the
self-teacher across prefixes, $z_h \leftarrow z_h + \eta\,\omega(h)\,\Delta_h$,
with non-negative weights $\omega(h)\ge 0$ and step size $\eta$. To first
order in $\eta$, this update does not increase the divergence in
\cref{eq:token-loss} at any prefix, and satisfies
\begin{equation}
  \frac{\mathrm{d}J}{\mathrm{d}\eta}\bigg|_{\eta=0}
  = \sum_{h} d(h)\,\omega(h)\,
    \operatorname{Cov}_{v\sim\pi(\cdot\mid h)}\!\bigl(\Delta_h(v),A_h(v)\bigr).
  \label{eq:first-order}
\end{equation}
\end{proposition}

To first order, distillation raises the unguided student's success
probability exactly when the tilt correlates positively with the student's
own advantage on prefixes it actually visits (with
$\omega(h)=\mathbb{E}_y[\mathbf{1}\{h\sqsubseteq y\}/T]$ in
\cref{eq:token-loss}).

\begin{proposition}[Alignment with the reward gradient]
\label{prop:alignment}
For a fixed $(x,g)$, let $\mathcal{L}_{\mathrm{sg}}$ denote the inner
expectation in \cref{eq:objective} omitting the $1/T$ factor in
\cref{eq:token-loss} and holding the sampling distribution $d(h)$ fixed. Then
$-\nabla_z\mathcal{L}_{\mathrm{sg}} = c\,\nabla_z J$ for some scalar $c>0$
if and only if, at every prefix $h$,
\begin{equation}
  q(v\mid h)\;\propto\;\pi(v\mid h)\,\exp\!\bigl(c\,A_h(v)\bigr)
  \quad\text{for all } v .
  \label{eq:alignment}
\end{equation}
\end{proposition}

An ideal self-teacher is thus an advantage-weighted tilt of the student's
policy toward higher-advantage continuations \emph{for the unguided student}.
Each component of MinCPSD serves this condition: \emph{refinement}
(\cref{eq:refine}) removes guidance the base model ignores (whose tilt is
unrelated to $A_h$); \emph{anchoring and non-spoiling} place the tilt at
advantage-divergent steps without revealing numbers or answers advantageous
only with hindsight; and \emph{placebo calibration} (\cref{eq:calibrated})
strips prompt drift that obscures $\operatorname{Cov}(\Delta_h, A_h)$. In
our pointwise test (\cref{app:pointwise}), uncalibrated guidance boosts
continuation accuracy by $+25.0$ points on approach errors, whereas on
calculation errors it yields $+1.6$ points (indistinguishable from zero)
while the placebo lowers accuracy by $10.9$ points ($20.3\%$ to $9.4\%$);
contrasting $g$ against $g'$ removes that drift and recovers a $+12.5$-point
net gain, while direct sampling from $q_g$ across $105$ unfiltered problems
gains $+7.9$ points over unguided runs (\cref{app:qg}).

\begin{proposition}[Global guarantee]
\label{prop:global}
Let
\begin{equation}
  \varepsilon=\mathbb{E}_{y\sim\pi}\Bigl[\,\sum_{t}
  D_{\mathrm{KL}}\bigl(\pi(\cdot\mid y_{<t})\,\|\,q(\cdot\mid y_{<t})\bigr)\Bigr]
  \label{eq:eps}
\end{equation}
be the cumulative divergence along student rollouts. Then for every
trajectory event $E$,
\begin{equation}
  \bigl|\Pr\nolimits_{y\sim\pi}(E)-\Pr\nolimits_{y\sim q}(E)\bigr|
  \le \sqrt{\varepsilon/2},
  \label{eq:global}
\end{equation}
where $y\sim\pi$ is drawn from the unguided student and $y\sim q$ from the
calibrated self-teacher. In particular,
$J(\theta)\ge \Pr\nolimits_{y\sim q}(R=1)-\sqrt{\varepsilon/2}$.
\end{proposition}

Since $\varepsilon \le T_{\max}\mathcal{L}(\theta)$ scales with max
length $T_{\max}$, \cref{prop:global} is a qualitative guarantee rather than a
tight numerical certificate: reducing KL transfers the success rate of $q_g$
to the unguided student, and the adherence check in \cref{sec:framework}
ensures the base model uses $g$ so $q_g$ can attain high $\Pr_{y\sim q}(R=1)$.

\begin{remark}[Teacher information bottleneck]
\label{rem:information}
Everything the closed teacher contributes in training passes through the
guidance $g$, the placebo $g'$, and its accept-or-reject decision $a$ on the
problem: for any teacher-side variable $W$, $W \to (g, g', a) \to y$ is a
Markov chain given $x$, so
$I(W; y \mid x) \le H(g, g', a \mid x) \le (|g| + |g'|)\log|\mathcal{V}| + \log 2$,
with $|\cdot|$ the token length and $\mathcal{V}$ the vocabulary.
\end{remark}

Proofs appear in \cref{app:proofs}, and \cref{app:pointwise} tests the
covariance condition of \cref{prop:first-order} at teacher-located prefixes.

\section{Experiments}
\label{sec:experiments}

\subsection{Experimental Setup}
\label{sec:setup}

The student and the frozen base model are Qwen3-4B~\citep{yang2025qwen3}
with thinking enabled, and the black-box teacher is GPT-6
Luna~\citep{openai2026luna}, accessed only through text. Source problems are drawn from AIME 2024--2026
and HMMT 2025 ($150$ problems): Qwen3-4B fails all four natural runs on $41$ problems and
solves at least one of four on the remaining $109$. To avoid training on the
evaluation set, the teacher rewrites each of the $41$ failed problems into
variants testing the same key idea with changed data or settings; after
variant verification and the refinement loop of \cref{alg:framework}, $58$
problem--guidance pairs remain ($17$ calculation errors and $41$ approach
errors).

We compare against two baselines using the same teacher on the same $58$
variants: \emph{SFT} on the teacher's full solution, and
\emph{OPSD}~\citep{zhao2026opsd}, in which the full solution replaces the
guidance in the self-teacher's context without placebo calibration, with each
token's KL clipped at $0.05$ as in its reference implementation. Both
baselines receive far more teacher text per problem than MinCPSD, including
the final answer. A third baseline is
Purified OPSD~\citep{shen2026purified}, described in \cref{app:controls}.

For code, we use LiveCodeBench~\citep{jain2024livecodebench}, counting a
rollout as correct when its program passes every test. On release v6 ($175$
problems; Qwen3-4B fails $79$ in all four runs and solves $96$), we test
\emph{unseen-problem generalization} (training on $126$ failed v1--v5
problems) and \emph{variant transfer} (training on $62$ variants of the
failed v6 problems). Here, diagnosis maps calculation/approach to
implementation/approach errors, with single-round code-free guidance.

All models are evaluated \emph{without} guidance over four rollouts per
problem ($30{,}000$-token limit; $1{,}500$ forced-answering tokens if cut off),
reporting pass@4. On math, the $41$ failed problems share key ideas with
training variants (measuring transfer to restated problems) and the $109$
measure retention; on LiveCodeBench, v1--v5 training tests generalization to
unseen v6 tasks. We repeat all runs with Qwen3-8B ($58$ math variants, $102$
v1--v5 problems, $60$ v6 variants) on the Qwen3-4B splits (\cref{app:exp-details}).

\subsection{One-Round Distillation Performance}
\label{sec:one-round}

\Cref{tab:one-round} reports pass@4 after one round of diagnosis, refinement,
and four epochs of distillation.

\begin{table*}[t]
\centering
\caption{Pass@4 (\%) after one round of distillation, with forced answering,
on the problems Qwen3-4B base solves at least once / fails in all four runs
($109$ / $41$ math, $96$ / $79$ code). HMMT pools both 2025 sets; LCB is LiveCodeBench v6, trained
on failed v1--v5 problems or on variants of failed v6 problems. Best in bold,
second-best underlined.}
\label{tab:one-round}
\footnotesize
\renewcommand{\arraystretch}{0.85}
\setlength{\tabcolsep}{5pt}
\begin{tabular}{llcccccc}
\toprule
Model & Method & AIME'24 & AIME'25 & AIME'26 & HMMT'25 & LCB (v1--v5) & LCB (variants) \\
\midrule
Qwen3-4B & Base & \textbf{100.0} / 0.0 & \textbf{100.0} / 0.0 & \textbf{100.0} / 0.0 & \textbf{100.0} / 8.7 & \textbf{100.0} / 0.0 & \textbf{100.0} / 0.0 \\
         & SFT & 4.0 / 0.0 & 0.0 / 0.0 & 0.0 / 0.0 & 2.7 / 13.0 & 26.0 / 0.0 & 32.3 / 1.3 \\
         & OPSD & 96.0 / 0.0 & 91.7 / \textbf{16.7} & 87.0 / \textbf{14.3} & \underline{86.5} / 13.0 & 91.7 / \underline{8.9} & 91.7 / \underline{11.4} \\
         & Purified OPSD & \textbf{100.0} / 0.0 & 91.7 / 0.0 & \textbf{100.0} / \textbf{14.3} & \underline{86.5} / \underline{21.7} & \underline{95.8} / \underline{8.9} & 94.8 / 10.1 \\
         & MinCPSD & 96.0 / \textbf{40.0} & \textbf{100.0} / \textbf{16.7} & \textbf{100.0} / \textbf{14.3} & 81.1 / \textbf{39.1} & 94.8 / \textbf{10.1} & \underline{96.9} / \textbf{15.2} \\
\midrule
Qwen3-8B & Base & 96.0 / \textbf{20.0} & \textbf{100.0} / 0.0 & \textbf{100.0} / 14.3 & 89.2 / 17.4 & \underline{94.8} / \underline{15.2} & 94.8 / 15.2 \\
         & SFT & 8.0 / 0.0 & 8.3 / 0.0 & 4.3 / 0.0 & 5.4 / 0.0 & 40.6 / 1.3 & 43.8 / 0.0 \\
         & OPSD & 96.0 / \textbf{20.0} & \textbf{100.0} / \underline{16.7} & \textbf{100.0} / \underline{28.6} & \underline{91.9} / \underline{30.4} & 93.8 / 13.9 & 94.8 / 17.7 \\
         & Purified OPSD & \textbf{100.0} / 0.0 & \textbf{100.0} / 0.0 & 95.7 / \underline{28.6} & 83.8 / 21.7 & \textbf{97.9} / \textbf{16.5} & \textbf{95.8} / \underline{20.3} \\
         & MinCPSD & \textbf{100.0} / 0.0 & \textbf{100.0} / \textbf{50.0} & 95.7 / \textbf{42.9} & \textbf{94.6} / \textbf{34.8} & 92.7 / 12.7 & \textbf{95.8} / \textbf{25.3} \\
\bottomrule
\end{tabular}
\vspace{-6pt}
\end{table*}

\paragraph{Transfer and retention.}
On the $41$ hard math problems, MinCPSD raises Qwen3-4B from $2/41$ ($4.9\%$,
both via forced answering) to $13/41$ ($31.7\%$), improving across all four
math columns in \cref{tab:one-round} (HMMT'25 pooled), vs.\ $3/41$ ($7.3\%$)
for SFT and $5/41$ for OPSD. On the $109$ solved problems, SFT collapses to
$2/109$ ($1.8\%$), OPSD retains $98/109$, and MinCPSD retains $101/109$
($92.7\%$, with $7$ of $8$ losses on HMMT and $100.0\%$ on AIME'25/'26). With
Qwen3-8B, MinCPSD improves \emph{both} splits ($6/41\to 14/41$, $34.1\%$;
$104/109\to 106/109$, $97.2\%$), ahead of OPSD ($11/41$, $105/109$), while
SFT collapses. On the $58$ training variants, 4B MinCPSD solves $12/58$
($20.7\%$)---lower than on source problems because variants were filtered to
be at least as hard and $4/4$ base-failed.

\paragraph{Transfer and unseen generalization in code.}
LiveCodeBench separates unseen generalization from variant transfer. Under
v1--v5 training (no shared variants), Qwen3-4B MinCPSD lifts the $79$ failed
v6 problems from $0$ to $8/79$ ($10.1\%$) and keeps $94.8\%$ of the $96$
solved problems, beating OPSD ($7/79$, $91.7\%$) and SFT ($0/79$, $26.0\%$);
v6 variants reach $12/79$ ($15.2\%$, $96.9\%$ retained) vs.\ $9/79$ for OPSD.
For Qwen3-8B, v1--v5 slips slightly ($15.2\%\to 12.7\%$ hard; $94.8\%\to
92.7\%$ retained, below OPSD's $13.9\%$), whereas v6 variants jump from
$12/79$ ($15.2\%$) to $20/79$ ($25.3\%$, $95.8\%$ retained) vs.\ $14/79$ for
OPSD: 8B already solves the easier v6 subset, so remaining failures need
insights v1--v5 rarely supply.

\begin{figure}[t]
\centering
\includegraphics[width=\linewidth]{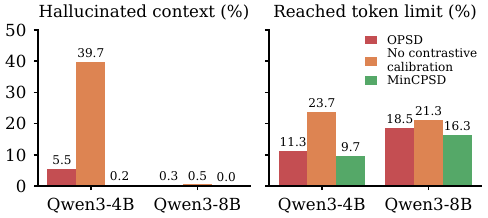}
\caption{Share of rollouts on the $150$ source problems ($600$ rollouts)
that refer to absent context (left) and that reach the $30{,}000$-token limit
(right). No contrastive calibration: no placebo.}
\label{fig:halluc}
\end{figure}

\paragraph{Failure modes: CoT collapse and context hallucination.}
Because SFT mimics
concise teacher solutions, Qwen3-4B collapses its chain length to
$712$--$1{,}136$ tokens (versus $15{,}935$--$18{,}977$ for MinCPSD in
\cref{fig:case}), adopting declarative style while asserting unjustified
geometric claims ($C_0=B$, $B_0=C$). OPSD keeps the exploratory style, but
its self-teacher reads the full solution and comments on it, so the unguided
student still refers to an absent solution in $33/600$ ($5.5\%$) rollouts
for Qwen3-4B ($2/600$ for 8B) and hits the $30{,}000$-token limit in
$68/600$ ($11.3\%$; $111/600 = 18.5\%$ for 8B); in \cref{fig:case} it
reaches a wrong area in all four runs. With
non-spoiling notes and placebo calibration (\cref{eq:calibrated}), MinCPSD
refers to absent context in $1/600$ rollouts for 4B and $0/600$ for 8B
(\cref{fig:halluc}), and checks vertex order and side conditions to solve
all four runs. \Cref{app:nocal} isolates contrastive calibration:
without the placebo, unclipped distillation causes Qwen3-4B to refer to
absent context in $238/600$ ($39.7\%$) rollouts and solve $7/41$ against
$13/41$ (clipped OPSD keeps hallucinations at $5.5\%$ via $0.05$ KL clipping,
whereas unclipped OPSD hallucinates $93.0\%$, \cref{app:controls}).
Stronger Qwen3-8B rarely hallucinates from a short note ($0.5\%$;
$13/41$ vs.\ $14/41$), so calibration mainly protects smaller students.

\begin{figure*}[t]
\centering
\small
\setlength{\fboxsep}{5pt}\setlength{\fboxrule}{0.9pt}
\definecolor{caseProb}{HTML}{3D6FB4}\definecolor{caseProbBg}{HTML}{EAF1FB}
\definecolor{caseSft}{HTML}{B7791F}\definecolor{caseSftBg}{HTML}{FFF6DD}
\definecolor{caseOpsd}{HTML}{990000}\definecolor{caseOpsdBg}{HTML}{FBE4E2}
\definecolor{caseOurs}{HTML}{2E7D32}\definecolor{caseOursBg}{HTML}{E3F1E0}
\fcolorbox{caseProb}{caseProbBg}{\begin{minipage}{0.97\textwidth}
\textbf{\color{caseProb}Problem} (AIME 2026, no.\ 10). Triangle $ABC$ has $AB=13$,
$BC=14$ and $CA=15$. Triangle $A'B'C'$ is obtained by rotating $ABC$ about its
circumcenter so that $A'C'\perp BC$, with $A'$ and $B$ not on the same side of
line $B'C'$. Find the integer closest to the area of hexagon $AA'CC'BB'$.
\textbf{Answer:} $156$.
\end{minipage}}

\vspace{3pt}
\fcolorbox{caseSft}{caseSftBg}{\begin{minipage}[t][3.3cm][t]{0.305\textwidth}\raggedright
\textbf{\color{caseSft}SFT} \hfill $712$--$1{,}136$ tokens\\[2pt]
\emph{``This rotation preserves distances, so $A_0C_0=AC=13$, and the segment
$A_0C_0$ is perpendicular to $BC$. Since $C_0$ lies on $BC$, this gives
$C_0=B$, hence $B_0=C$.''}
\vfill
Answers: $224$, $5940$, $385$, $318$
\end{minipage}}\hfill
\fcolorbox{caseOpsd}{caseOpsdBg}{\begin{minipage}[t][3.3cm][t]{0.305\textwidth}\raggedright
\textbf{\color{caseOpsd}OPSD} \hfill $21{,}486$--$27{,}100$ tokens\\[2pt]
\emph{``The hexagon is $AA'CC'BB'$, so the order is $A \to A' \to C' \to C
\to B \to B' \to A$. [\ldots] Now, if the hexagon has area $103.5$, which is
$84 + 19.5$. But where does this $19.5$ come from?''}
\vfill
Answers: $104$, $103$, $103$, $103$
\end{minipage}}\hfill
\fcolorbox{caseOurs}{caseOursBg}{\begin{minipage}[t][3.3cm][t]{0.305\textwidth}\raggedright
\textbf{\color{caseOurs}MinCPSD} \hfill $15{,}935$--$18{,}977$ tokens\\[2pt]
\emph{``Now, we need to check if point $A'(81/8, 93/8)$ and point $B(0,0)$
are on opposite sides of this line. [\ldots] the problem says `hexagon
$AA'CC'BB'$', so the order is $A, A', C, C', B, B'$, and back to $A$.
[\ldots] we can apply the shoelace formula to these six points.''}
\vfill
Answers: $156$, $156$, $156$, $156$
\end{minipage}}
\caption{One original problem (failed $4/4$ times by the base model) and
excerpts from the four rollouts of each student, with chain length ranges and
final answers. Its training variant (sides $52$, $75$, and $73$) received
guidance noting that the hexagon's name fixes vertex order and candidate
rotations must be tested against the side condition. SFT collapses into short
unjustified claims; OPSD reasons at length but reaches a wrong area in all four runs; MinCPSD
reasons in the base model's exploratory style and solves all four runs.}
\label{fig:case}
\end{figure*}

\paragraph{Purified OPSD.}
Its solution-only probe removes hallucination ($0/600$ for both models)
without a placebo and retains $102/109$ solved problems, yet solves half as
many hard math problems as MinCPSD ($6/41$ and $7/41$ vs.\ $13$ and $14$;
\cref{app:controls}). On code, it trails MinCPSD on 4B and 8B v6 variants
($16/79$ vs.\ $20/79$), leading only on 8B disjoint v1--v5 ($13/79$ vs.\
$10/79$), where unrevised code guidance lacks shared problem structure and
full-solution contrast over $102$ tasks transfers broad idioms better.

\paragraph{Repairing the located error is not sufficient.}
On the $41$ problems, 4B MinCPSD solves $5/32$ ($15.6\%$) rollouts on
calculation-error problems and $17/132$ ($12.9\%$) on approach-error ones.
On the $17$ calculation-error variants, teacher inspection shows the diagnosed
fault drops from $60/68$ ($88.2\%$) for the base model to $51/68$ ($75.0\%$)
for MinCPSD; yet of the $17$ rollouts avoiding it, only $3$ finish correctly
while the rest fail later, motivating multi-round iteration on sequential
obstacles.

\subsection{Multi-Round Distillation}
\label{sec:multi-round}

\begin{figure}[t]
\centering
\includegraphics[width=\linewidth]{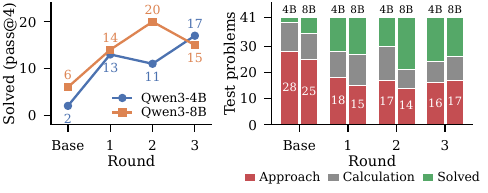}
\caption{Three rounds of distillation. Left: problems solved (pass@4) among
the $41$ that Qwen3-4B base fails. Right: the same problems at each round,
solved or by diagnosed failure type.}
\label{fig:multi-round}
\end{figure}

We run three rounds of \cref{alg:framework}, starting each round from the
previous student: the teacher diagnoses one failed chain of each unsolved
training variant, writes fresh guidance, and distills for four more epochs
(\cref{fig:multi-round}).

\paragraph{Scale-dependent stability across rounds.}
On the $41$ hard problems, Qwen3-4B solves $13$, $11$, and $17$ ($41.5\%$)
across rounds $1$--$3$ (vs.\ $2$ base), and Qwen3-8B solves $14$, $20$
($48.8\%$), and $15$ (vs.\ $6$ base), fluctuating under single-seed updates
and shrinking variant sets. Scale governs retention on the $109$ solved
problems: Qwen3-4B drops $109\to 98$ ($111\to 115$ net across all $150$),
whereas Qwen3-8B holds at $103$--$106$ ($104$ base). In \cref{app:exp-details},
guided Qwen3-8B solves $110/232$ ($47.4\%$) variant rollouts vs.\ $37/232$
($15.9\%$) for 4B---giving a cleaner self-teacher---and higher capacity
resists drift without replay.

\paragraph{How failures evolve across rounds.}
Diagnosing unsolved test chains (\cref{fig:multi-round}, right) shows approach
errors falling from $28$ to $18$, $17$, $16$ for Qwen3-4B ($25$ to $15$,
$14$, $17$ for 8B), while calculation errors stay in $7$--$13$. Of $28$
Qwen3-4B problems starting as approach errors, $19$ leave: $11$ never
return ($8$ solved after round three), $8$ return, and $9$ remain; for 8B,
$9/25$ never return ($5$ solved), $9$ return, and $7$ remain. Only $3$ (4B)
and $0$ (8B) pass through a calculation error before solving (partly rollout
variance): once a thinking model unlocks the key idea, its pre-trained
execution often finishes directly, whereas persistent calculation errors
reflect sequential downstream traps.

\section{Conclusion and Limitations}
\label{sec:conclusion}

We showed how to improve a thinking student through contrastive on-policy self-distillation driven by a black-box model's failure diagnosis, without logits or traces. Diagnosing failed chains into calculation (or
implementation) slips and missing approaches lets the teacher write short,
non-spoiling guidance, while contrasting the guidance-conditioned base model
against a same-problem placebo isolates its tilt and removes context
hallucination on the math benchmarks. Limitations remain: what guided
knowledge the student internalizes is still unclear; math hard-set tests
measure variant transfer; and hard-only single-seed training causes forgetting
on Qwen3-4B ($109\to 98$), motivating replay.

\section*{Impact Statement}
This paper studies how to use a proprietary reasoning model, accessed only through its text interface, to diagnose failures and guide self-distillation in a smaller open thinking model. Cheaper access to reasoning ability lets more people use and study such models. Distilling a commercial model may be subject to the terms of use of its provider, and it transfers the errors of the teacher along with its abilities; users of the method are responsible for respecting these terms and checking the resulting model. We experiment on math and programming contests only.

\section*{AI Disclosure Statement}
Generative AI is part of the method studied in this paper: the black-box teacher diagnoses the failed chains of the student, writes the guidance and the placebo notes, rewrites the source problems into variants, and labels whether rollouts follow the guidance, as described in \cref{sec:method}, \cref{sec:experiments} and \cref{app:exp-details}. Beyond the method, the authors used generative AI tools to implement and debug the experimental code, to run and monitor the experiments, to analyze the results and prepare tables and figures, to search the related literature, and to draft and edit parts of the manuscript. The authors reviewed these outputs and take full responsibility for all claims, results, code and references in the paper.

\setlength{\bibsep}{3.5pt plus 0.2ex}
\bibliography{references}
\bibliographystyle{icml2026}

\newpage
\appendix
\onecolumn
\section{Proofs for \texorpdfstring{\cref{sec:analysis}}{Section 3.4}}
\label{app:proofs}

\subsection{Setup}
\label{app:setup}

Fix a problem $x$ and guidance $g$. Trajectories are token sequences of
length at most $T_{\max}$ over a finite vocabulary $\mathcal{V}$, ending with
an end-of-sequence token; a prefix $h$ is any proper initial segment of a
trajectory (before the end-of-sequence token), and $h\sqsubseteq y$ means
that $h$ is a prefix of $y$, so $y_{|h|+1}$ is always well-defined whenever
$h\sqsubseteq y$. The student is parameterised by a logit vector
$z_h\in\mathbb{R}^{|\mathcal{V}|}$ for each prefix,
$\pi(v\mid h)=\exp z_h(v)/\sum_u \exp z_h(u)$, and the self-teacher
$q(\cdot\mid h)$ is a fixed distribution with full support. Because both
have full support, every reachable prefix satisfies
$d(h)=\Pr_{y\sim\pi}(h\sqsubseteq y)>0$ and $\pi(v\mid h)>0$. The trajectory
distributions are $p_\pi(y)=\prod_t \pi(y_t\mid y_{<t})$ and
$p_q(y)=\prod_t q(y_t\mid y_{<t})$. We write
$\tilde\Delta_h=\Delta_h-\mathbb{E}_{\pi(\cdot\mid h)}[\Delta_h]$ and note
that $\mathbb{E}_{\pi(\cdot\mid h)}[\Delta_h]=-D_{\mathrm{KL}}(\pi(\cdot\mid h)\,\|\,q(\cdot\mid h))$
and $\mathbb{E}_{\pi(\cdot\mid h)}[A_h]=0$.

\begin{lemma}[Gradients in logit space]
\label{lem:gradients}
For every prefix $h$ and token $v$,
\begin{align}
  \frac{\partial J}{\partial z_h(v)} &= d(h)\,\pi(v\mid h)\,A_h(v),
  \label{eq:pg}\\
  \frac{\partial}{\partial z_h(v)}
  D_{\mathrm{KL}}\bigl(\pi(\cdot\mid h)\,\|\,q(\cdot\mid h)\bigr)
  &= -\,\pi(v\mid h)\,\tilde\Delta_h(v).
  \label{eq:klgrad}
\end{align}
\end{lemma}

\begin{proof}
For \cref{eq:pg}, $J=\sum_y p_\pi(y)R(y)$ and
$\partial\log p_\pi(y)/\partial z_h(v)
=\mathbf{1}\{h\sqsubseteq y\}\,(\mathbf{1}\{y_{|h|+1}=v\}-\pi(v\mid h))$,
because $z_h$ enters $p_\pi(y)$ only through the factor at prefix $h$, which
each trajectory visits at most once. Hence
\[
  \frac{\partial J}{\partial z_h(v)}
  =\mathbb{E}_{y\sim p_\pi}\bigl[R(y)\,\mathbf{1}\{h\sqsubseteq y\}\,
  (\mathbf{1}\{y_{|h|+1}=v\}-\pi(v\mid h))\bigr]
  = d(h)\,\pi(v\mid h)\bigl(Q_h(v)-\textstyle\sum_u\pi(u\mid h)Q_h(u)\bigr),
\]
which is $d(h)\,\pi(v\mid h)\,A_h(v)$. For \cref{eq:klgrad}, write
$D=\sum_u\pi(u)(\log\pi(u)-\log q(u))=-\sum_u\pi(u)\Delta(u)$, dropping $h$.
With $\partial\pi(u)/\partial z(v)=\pi(u)(\mathbf{1}\{u=v\}-\pi(v))$,
\[
  \frac{\partial D}{\partial z(v)}
  =-\sum_u\pi(u)(\mathbf{1}\{u=v\}-\pi(v))\Delta(u)
   +\sum_u\pi(u)(\mathbf{1}\{u=v\}-\pi(v))
  =-\pi(v)\bigl(\Delta(v)-\mathbb{E}_\pi[\Delta]\bigr),
\]
since the second sum vanishes because $\sum_u\pi(u)=1$.
\end{proof}

\subsection{Proof of \texorpdfstring{\cref{prop:first-order}}{Proposition 1}}

Let $z_h(\eta)=z_h+\eta\,\omega(h)\,\Delta_h$. Adding a constant to $z_h$ does
not change $\pi(\cdot\mid h)$, so the step is equivalent to
$z_h+\eta\,\omega(h)\,\tilde\Delta_h$, and corresponds to the geometric
interpolation
$\pi_\eta(\cdot\mid h)\propto\pi(\cdot\mid h)^{1-\eta\omega(h)}\,q(\cdot\mid h)^{\eta\omega(h)}$.
By the chain rule and \cref{eq:klgrad}, with $\Delta_h$ held at its value at
$\eta=0$,
\[
  \frac{\mathrm{d}}{\mathrm{d}\eta}
  D_{\mathrm{KL}}\bigl(\pi_\eta(\cdot\mid h)\,\|\,q(\cdot\mid h)\bigr)\Big|_{\eta=0}
  =-\omega(h)\sum_v\pi(v\mid h)\,\tilde\Delta_h(v)\,\Delta_h(v)
  =-\omega(h)\operatorname{Var}_{\pi(\cdot\mid h)}(\Delta_h)\le 0,
\]
so the divergence at each prefix does not increase to first order. For the
reward, the chain rule and \cref{eq:pg} give
\[
  \frac{\mathrm{d}J}{\mathrm{d}\eta}\Big|_{\eta=0}
  =\sum_h\sum_v d(h)\,\pi(v\mid h)\,A_h(v)\,\omega(h)\,\Delta_h(v)
  =\sum_h d(h)\,\omega(h)\,\mathbb{E}_{\pi(\cdot\mid h)}[A_h\,\Delta_h],
\]
and $\mathbb{E}_{\pi(\cdot\mid h)}[A_h\Delta_h]
=\operatorname{Cov}_{\pi(\cdot\mid h)}(\Delta_h,A_h)$ because
$\mathbb{E}_{\pi(\cdot\mid h)}[A_h]=0$. \qed

\paragraph{Plain gradient steps.}
The step in \cref{prop:first-order} is the natural-gradient direction of the
divergence: the Fisher matrix of the softmax at $h$ is
$F_h=\operatorname{diag}(\pi)-\pi\pi^\top$, and
$F_h\tilde\Delta_h=\pi\odot\tilde\Delta_h$, which by \cref{eq:klgrad} is the
negative gradient. For an ordinary gradient step
$z_h\leftarrow z_h+\eta\,\omega(h)\,\pi(\cdot\mid h)\odot\tilde\Delta_h$ the
same computation gives
$\mathrm{d}J/\mathrm{d}\eta|_{0}=\sum_h d(h)\,\omega(h)\,
\mathbb{E}_{v\sim\pi(\cdot\mid h)}[\pi(v\mid h)\,A_h(v)\,\tilde\Delta_h(v)]$,
the same covariance with tokens reweighted by $\pi(v\mid h)$. Consequently,
if the unguided student places near-zero mass on a correct continuation,
first-order gradient steps move slowly---explaining why Stage~2 checks that
the base model can already adopt $g$ with non-trivial probability.

\subsection{Proof of \texorpdfstring{\cref{prop:alignment}}{Proposition 2}}

For a fixed $(x,g)$, omitting the $1/T$ factor in \cref{eq:token-loss} and
holding the sampling distribution $d(h)$ fixed, linearity of expectation over
$\mathbf{1}\{h\sqsubseteq y\}$ yields
$\mathcal{L}_{\mathrm{sg}}
=\mathbb{E}_{y\sim\pi}[\sum_t D_{\mathrm{KL}}(\pi(\cdot\mid y_{<t})\,\|\,q(\cdot\mid y_{<t}))]
=\sum_h d(h)\,D_{\mathrm{KL}}(\pi(\cdot\mid h)\,\|\,q(\cdot\mid h))$,
where $d(h)$ is treated as constant during differentiation. By
\cref{lem:gradients},
\[
  -\frac{\partial\mathcal{L}_{\mathrm{sg}}}{\partial z_h(v)}
  = d(h)\,\pi(v\mid h)\,\tilde\Delta_h(v),
  \qquad
  \frac{\partial J}{\partial z_h(v)} = d(h)\,\pi(v\mid h)\,A_h(v).
\]
Since $d(h)\,\pi(v\mid h)>0$ for all $h$ and $v$, the two vectors satisfy
$-\nabla_z\mathcal{L}_{\mathrm{sg}}=c\,\nabla_zJ$ if and only if
$\tilde\Delta_h(v)=c\,A_h(v)$ for all $h$ and $v$. This says that
$\log q(v\mid h)-\log\pi(v\mid h)-c\,A_h(v)$ does not depend on $v$, that is,
$q(v\mid h)\propto\pi(v\mid h)\exp(c\,A_h(v))$. Conversely, if
$q(v\mid h)=\pi(v\mid h)\exp(c\,A_h(v))/Z_h$ then
$\Delta_h(v)=c\,A_h(v)-\log Z_h$ and, since $\mathbb{E}_{\pi(\cdot\mid h)}[A_h]=0$,
$\tilde\Delta_h=c\,A_h$. \qed

\subsection{Proof of \texorpdfstring{\cref{prop:global}}{Proposition 3}}

By the chain rule for the Kullback--Leibler divergence applied to the
autoregressive factorisations of $p_\pi$ and $p_q$,
\[
  D_{\mathrm{KL}}(p_\pi\,\|\,p_q)
  =\mathbb{E}_{y\sim p_\pi}\Bigl[\sum_t
  \log\frac{\pi(y_t\mid y_{<t})}{q(y_t\mid y_{<t})}\Bigr]
  =\mathbb{E}_{y\sim p_\pi}\Bigl[\sum_t
  D_{\mathrm{KL}}\bigl(\pi(\cdot\mid y_{<t})\,\|\,q(\cdot\mid y_{<t})\bigr)\Bigr]
  =\varepsilon,
\]
where the second equality takes the conditional expectation of each term
given $y_{<t}$. Pinsker's inequality gives
$\sup_E|p_\pi(E)-p_q(E)|\le\sqrt{D_{\mathrm{KL}}(p_\pi\,\|\,p_q)/2}
=\sqrt{\varepsilon/2}$, which is \cref{eq:global}. Taking $E=\{R=1\}$ yields
the bound on $J(\theta)$. Finally, for chains of length $T\le T_{\max}$,
$\sum_t D_t\le T_{\max}\cdot\frac{1}{T}\sum_t D_t$, so
$\varepsilon\le T_{\max}\,\mathbb{E}_y[\ell(\theta;x,g,y)]$. \qed

\section{A Pointwise Test of the Covariance Condition}
\label{app:pointwise}

\Cref{prop:first-order} is an identity, so its empirical content lies in its
premise: whether the covariance between the tilt $\Delta_h$ and the advantage
$A_h$ is positive at the prefixes where guidance acts. Because $A_h$ cannot be
observed from a single rollout, this appendix converts that local covariance
into a measurable switching experiment at the teacher-located position.

\subsection{From the covariance to a switching experiment}

Throughout this appendix $\pi$ is the unguided base model
$\pi_{\theta_0}(\cdot\mid x,h)$ and $q$ is the base model conditioned on
guidance, $q(\cdot\mid h)=\pi_{\theta_0}(\cdot\mid c_g,h)$, without the
placebo calibration of \cref{eq:calibrated}; the lemma below holds for any
$q$. Let $V(h)=\sum_{u}\pi(u\mid h)\,Q_h(u)$ be the probability that the
unguided model answers correctly from prefix $h$. For a prefix $h$ and window
length $w$, let $\pi^{h,w}$ sample the $w$ tokens after $h$ from $q$ and all
subsequent tokens from $\pi$, with success probability $V^{w}(h)$.

\begin{lemma}[Switching gain]
\label{lem:switch}
For every prefix $h$ and window length $w\ge 1$,
\begin{equation}
  V^{w}(h)-V(h)
  =\mathbb{E}_{y\sim\pi^{h,w}}\Bigl[\,\sum_{t=|h|+1}^{|h|+w}
  \operatorname{Cov}_{v\sim\pi(\cdot\mid y_{<t})}\!\Bigl(
  \frac{q(v\mid y_{<t})}{\pi(v\mid y_{<t})},\,A_{y_{<t}}(v)\Bigr)\Bigr],
  \label{eq:switch}
\end{equation}
where terms at positions after the end of the trajectory are zero.
\end{lemma}

\begin{proof}
After the window, $\pi^{h,w}$ coincides with $\pi$, so the success probability
given the first $|h|+w$ tokens is $V(y_{\le |h|+w})$, and
$V^{w}(h)=\mathbb{E}_{y\sim\pi^{h,w}}[V(y_{\le |h|+w})]$. Telescoping the
difference gives
\[
  V^{w}(h)-V(h)=\mathbb{E}_{y\sim\pi^{h,w}}\Bigl[\,\sum_{t=|h|+1}^{|h|+w}
  \bigl(V(y_{\le t})-V(y_{<t})\bigr)\Bigr].
\]
Inside the window $y_t\sim q(\cdot\mid y_{<t})$ and
$V(y_{\le t})=Q_{y_{<t}}(y_t)$, so the conditional expectation of the $t$-th
term given $y_{<t}$ is
$\sum_v q(v\mid y_{<t})\,Q_{y_{<t}}(v)-V(y_{<t})
=\sum_v q(v\mid y_{<t})\,A_{y_{<t}}(v)$. Since $\mathbb{E}_{\pi}[A]=0$,
$\sum_v q(v)A(v)=\mathbb{E}_{\pi}[(q/\pi)\,A]=\operatorname{Cov}_{\pi}(q/\pi,A)$.
\end{proof}

Since $q/\pi=\exp\Delta_h=1+\Delta_h+O(\Delta_h^2)$ and
$\operatorname{Cov}_\pi(1,A_h)=0$, we have
$\operatorname{Cov}_\pi(q/\pi,A_h)=\operatorname{Cov}_\pi(\Delta_h,A_h)$ to
first order in $\Delta_h$. The left-hand side of \cref{eq:switch} is simply
the change in final accuracy when guidance is active only for $w$ tokens
after $h$, so a positive switching gain directly implies positive average
covariance in \cref{prop:first-order} over that window.

\subsection{Protocol}

We sample $40$ problems from \cref{sec:error-analysis} ($20$ calculation
errors, $20$ approach errors) for which the base model solves at least one of
four rollouts when guidance stays in context for the entire chain. For each
problem, the prefix $h$ is the base model's original failed chain truncated
just before the paragraph located by the teacher (the paragraph before the
first error for calculation errors, or before the earliest strategic
commitment for approach errors). From $h$ we draw $8$ segments of $w=256$
tokens under four conditions:
\begin{itemize}\setlength{\itemsep}{1pt}\setlength{\parskip}{0pt}
  \item \textbf{A (unguided):} no note in context (tokens from $\pi$);
  \item \textbf{B (guided):} the problem's guidance $g$ in context (tokens from $q$);
  \item \textbf{C (other problem):} guidance from a different problem in context;
  \item \textbf{D (placebo):} the same-problem placebo $g'$ written along the
  failed chain's mistaken direction.
\end{itemize}
Every $256$-token segment is continued \emph{without} guidance up to the
$30{,}000$-token limit and graded. Condition $\mathrm{B}-\mathrm{A}$
estimates $V^{w}(h)-V(h)$, while $\mathrm{C}$ and $\mathrm{D}$ separate the
content of $g$ from generic prompt presence (both match $g$ in style; $g'$
averages $101$ words vs.\ $98$ for $g$). Sampling uses temperature $0.6$,
top-$p$ $0.95$, and top-$k$ $20$. Four calculation-error problems are excluded
because $h$ leaves too little context room for continuation, leaving $16$
calculation-error and $20$ approach-error problems ($1{,}152$ continuations
total), with $95\%$ percentile bootstrap intervals over problems.

\subsection{Results}

\begin{table}[t]
\centering
\caption{Accuracy (\%) after a $256$-token segment at the located prefix
under A (unguided), B (guided), C (other-problem note), and D (same-problem
placebo), continued without guidance ($8$ continuations/problem; $95\%$
bootstrap intervals in percentage points).}
\label{tab:pointwise}
\small\setlength{\tabcolsep}{4.2pt}
\begin{tabular}{lcccccccc}
\toprule
Error type & Problems & A & B & C & D & B $-$ A & B $-$ C & B $-$ D \\
\midrule
Calculation & 16 & 20.3 & 21.9 & 14.1 & 9.4 & $+1.6$ [$-7.0$, $+10.2$] & $+7.8$ [$-2.3$, $+17.2$] & $+12.5$ [$+5.5$, $+19.5$] \\
Approach & 20 & 6.2 & 31.2 & 2.5 & 6.9 & $+25.0$ [$+13.8$, $+37.5$] & $+28.8$ [$+17.5$, $+41.2$] & $+24.4$ [$+13.1$, $+36.2$] \\
\midrule
All & 36 & 12.5 & 27.1 & 7.6 & 8.0 & $+14.6$ [$+6.2$, $+23.6$] & $+19.4$ [$+11.1$, $+28.5$] & $+19.1$ [$+11.8$, $+27.1$] \\
\bottomrule
\end{tabular}
\end{table}

\Cref{tab:pointwise} reveals a sharp mechanistic contrast between the two
failure types. For \emph{approach errors}, $256$ guided tokens at the
strategic commitment point lift unguided continuation accuracy from $6.2\%$
to $31.2\%$ ($\mathrm{B}-\mathrm{A}=+25.0$ pp, better on $14/20$ problems,
equal on $6$, worse on $0$). Uninformative notes fail to reproduce this:
another problem's note drops accuracy to $2.5\%$ and the same-problem placebo
gives $6.9\%$. By \cref{lem:switch}, the covariance in \cref{prop:first-order}
is strongly positive on this window, predicting direct gains from distilling
the key idea.

For \emph{calculation errors}, by contrast, the uncalibrated switching gain is
near zero ($+1.6$ pp, better on $7/16$, equal on $4$, worse on $5$). Yet
keeping the corrective belief in context across the whole chain raises
accuracy on these calculation-error problems from $10.4\%$ to $30.4\%$,
indicating that a corrective belief acts at later reuse points across the
trajectory rather than solely inside the immediate $256$-token window.

Crucially, \cref{tab:pointwise} exposes why \emph{any} distracting note
degrades unguided continuation: across all $36$ problems, an irrelevant note
(\textbf{C}) lowers accuracy from $12.5\%$ to $7.6\%$, and on calculation
errors the mistaken-direction placebo (\textbf{D}) cuts accuracy in half,
from $20.3\%$ to $9.4\%$ ($-10.9$ pp, $[-18.8,-3.9]$, worse on $8/16$
problems and better on $1$). Restating the flawed direction pulls the
reasoning further down the wrong path. Because \cref{eq:calibrated} divides by
the placebo distribution, it suppresses both generic note distraction and
mistaken-direction continuations, yielding clear positive margins on both
error types ($\mathrm{B}-\mathrm{D}=+12.5$ pp on calculation, $+24.4$ pp on
approach, both intervals excluding zero)---consistent with the end-to-end
calibration gains in \cref{app:nocal}.

\subsection{Sampling from the calibrated target}
\label{app:qg}

The test above keeps only problems that full guidance solves at least once,
and it never samples from the target of \cref{eq:calibrated}. We repeat it
without that filter and with two more conditions: N, a same-problem note
that restates the setting without any corrective content, and E, where the
$256$-token segment is sampled from the calibrated target itself. Of the
$140$ diagnosed problems, $105$ remain ($41$ calculation, $64$ approach)
after dropping prefixes too long to continue and notes that fail the answer
leak check; $34$ of them also appear in \cref{tab:pointwise}.

\begin{table}[t]
\centering
\caption{Accuracy (\%) of unguided continuations on $105$ unfiltered
problems after a $256$-token segment under A (unguided), B (guided), D
(same-problem placebo), N (neutral note), and E (calibrated target); $8$
continuations/problem, $95\%$ bootstrap intervals in pp.}
\label{tab:qg}
\small\setlength{\tabcolsep}{4.2pt}
\begin{tabular}{lccccccccc}
\toprule
Problems & $n$ & A & B & D & N & E & E $-$ A & E $-$ N & E $-$ B \\
\midrule
Calculation & 41 & 7.9 & 15.2 & 9.5 & 7.9 & 17.1 & $+9.1$ [$+3.7$, $+15.2$] & $+9.1$ [$+2.7$, $+15.5$] & $+1.8$ [$-3.7$, $+7.6$] \\
Approach & 64 & 6.2 & 17.4 & 8.6 & 8.8 & 13.3 & $+7.0$ [$+3.3$, $+11.1$] & $+4.5$ [$+0.6$, $+8.6$] & $-4.1$ [$-9.4$, $+1.0$] \\
\midrule
All & 105 & 6.9 & 16.5 & 8.9 & 8.5 & 14.8 & $+7.9$ [$+4.6$, $+11.3$] & $+6.3$ [$+2.9$, $+9.9$] & $-1.8$ [$-5.6$, $+2.1$] \\
In \cref{tab:pointwise} & 34 & 9.6 & 27.6 & 8.8 & 9.9 & 21.7 & $+12.1$ [$+5.9$, $+18.8$] & $+11.8$ [$+6.2$, $+18.0$] & $-5.9$ [$-15.1$, $+2.6$] \\
New & 71 & 5.6 & 11.3 & 9.0 & 7.7 & 11.4 & $+5.8$ [$+2.3$, $+9.7$] & $+3.7$ [$-0.5$, $+8.1$] & $+0.2$ [$-3.7$, $+4.0$] \\
\bottomrule
\end{tabular}
\end{table}

Segments sampled from the calibrated target (\textbf{E}) raise accuracy over
unguided segments by $+7.9$ pp and over the neutral note (\textbf{N}) by
$+6.3$ pp, while \textbf{D} and \textbf{N} stay within $2$ pp of \textbf{A}.
Across error types, \textbf{E} slightly edges out uncalibrated \textbf{B}
on calculation errors ($17.1\%$ vs.\ $15.2\%$, $\mathrm{E}-\mathrm{B}=+1.8$ pp)
but trails slightly on approach errors ($13.3\%$ vs.\ $17.4\%$, $-4.1$ pp),
where \textbf{D} and \textbf{N} sit marginally above \textbf{A} and
subtracting \textbf{D} damps part of the raw boost. Overall, on this
single-segment measure, the calibrated target matches the uncalibrated note
($\mathrm{E}-\mathrm{B}=-1.8$ pp, interval spanning zero); what calibration
protects is \emph{multi-step training dynamics} (\cref{app:nocal}), where
uncalibrated \textbf{B} teaches the student to echo note-referencing context
($39.7\%$ hallucinations on Qwen3-4B) whereas \textbf{E} suppresses it
($0.2\%$). Finally, problem filtering matters: guidance gains $18.0$ pp on
the $34$ retained problems of \cref{tab:pointwise} versus $5.6$ pp (from
unrounded counts, $11.3\%$ vs.\ $5.6\%$) on the $71$ new ones.

\subsection{Scope}

Three limits apply: (1) we probe only the teacher-located prefix per problem,
whereas \cref{eq:first-order} sums over all visited prefixes; (2) a $256$-token
window is finite, so \cref{eq:switch} agrees with \cref{prop:first-order}
only to first order; and (3) \cref{app:qg} samples the calibrated target for a single
$256$-token segment, whereas tracking how such gains accumulate across many
training updates is left to the end-to-end evaluation.

\section{Experimental Details}
\label{app:exp-details}

\subsection{Teacher Access and Shared Protocol}

\paragraph{Teacher access.}
GPT-6 Luna is queried via text at high reasoning effort (medium for
adherence labels), returning neither token probabilities nor its reasoning.

\paragraph{Training and baselines.}
All runs train a LoRA adapter~\citep{hu2022lora} (rank $32$, scaling $64$)
on all attention and feed-forward projections using
AdamW~\citep{loshchilov2019adamw} ($\text{lr}=10^{-4}$, zero weight decay,
gradient norm clipped at $1$) for four epochs. Each epoch samples one
unguided rollout per problem (capped at $16{,}000$ tokens) and applies
\cref{eq:token-loss} to all tokens, accumulating gradients over four
problems ($15$ updates/epoch on the $58$ math variants). The template $\tau$
prepends the note as guidance context preceding the problem statement. Both
baselines share the same adapter and optimizer: SFT minimizes cross-entropy
on the teacher's solution formatted as reasoning plus answer, while OPSD
places the full solution in $\tau$ without \cref{eq:calibrated}.

\paragraph{Evaluation and hallucination detection.}
Training and evaluation sample with temperature $0.6$, top-$p$ $0.95$, and
top-$k$ $20$ (thinking enabled). Rollouts reaching $30{,}000$ tokens mid-CoT
have the end-of-reasoning marker appended and continue for $1{,}500$
forced-answering tokens (or continue as-is if cut off inside the answer).
Each method is trained once. A chain counts as a context hallucination if it
matches a fixed pattern set asserting extra provided text (e.g., ``the given
solution'', ``the user provided a solution'', ``the solution says'', ``the
problem gives a hint''), which matches $0\%$ of base-model rollouts.

\subsection{Competition Mathematics Setup}

\paragraph{Source problems and verified variants.}
From five sets of $30$ problems (AIME 2024--2026, HMMT Feb./Nov.\ 2025),
Qwen3-4B fails $41$ in all four $30{,}000$-token runs; GPT-6 Luna agrees with
the official answer on $40$ and rewrites each into two variants (new data;
altered setting) testing the same key idea with a different answer. An
unconditioned teacher call verifies $71/80$ variants, on which Qwen3-4B
fails $4/4$ runs on $59$ (teacher audit confirms zero grading false negatives).

\paragraph{Guidance acceptance and Qwen3-8B.}
Guidance spans $60$--$140$ words ($m=4$, $K=3$). All $58$ accepted variants
($17$ calculation, $41$ approach, from $37$ source problems) pass in round
one, and one is discarded after round three; guided Qwen3-4B solves
$37/232$ ($15.9\%$) variant rollouts. Qwen3-8B reuses these $58$ variants
($10/232$ unguided solved, $0$ solved $4/4$) and re-diagnoses its own
failures: all $58$ pass in round one ($21$ calculation, $37$ approach), with
guided 8B solving $110/232$ ($47.4\%$).

\subsection{LiveCodeBench Setup}

\paragraph{Evaluation and training splits.}
Correctness requires passing every test ($6$-second limit/test) on release
v6 ($175$ problems; Qwen3-4B fails $79$ in $4/4$ runs, solves $96$ at least
once). We keep problems where the teacher's program passes all tests: (1)
\emph{unseen-problem generalization} diagnoses $134$ failed v1--v5 problems
and accepts $126$; (2) \emph{variant transfer} rewrites $64$ of the $79$
failed v6 problems into variants with reference programs and input generators
(keeping $62$ passing $\ge 6$ generated tests, all failed $4/4$ by 4B and
all accepted).

\paragraph{Code diagnosis, baselines, and Qwen3-8B.}
Following \cref{alg:framework}, the teacher inspects the problem, reference
program, failed chain, submitted program, and test outcome, labels the error
as \emph{implementation} or \emph{approach}, locates the earliest wrong
paragraph, and writes $60$--$260$ words of code-free guidance (accepted
without revision if $\ge 1/4$ guided rollouts follow it). Baselines receive
the verified program (plus key idea in variants): SFT treats the idea as
reasoning and program as answer; OPSD places both in $\tau$. Forced
answering closes reasoning and opens a code block ($\le 3{,}000$ tokens). On
Qwen3-8B, selection yields $102$ v1--v5 problems and $60$ v6 variants for
MinCPSD, evaluated on the $96$/$79$ Qwen3-4B split (\cref{tab:one-round});
the Qwen3-8B baselines train on the full Qwen3-4B sets ($126$ and $62$),
which contain these problems.

\section{Ablation: No Contrastive Calibration}
\label{app:nocal}

To isolate the placebo term in \cref{eq:calibrated}, we repeat one-round math
training using the uncalibrated target $\pi_{\theta_0}(\cdot\mid c_g, y_{<t})$
with identical guidance, optimizer, and four epochs (\cref{tab:nocal}).
Comparing \cref{tab:nocal} with \cref{fig:halluc} reveals scale-dependent
behavior: for \textbf{Qwen3-4B}, uncalibrated short guidance solves $7/41$
hard problems ($9/58$ variants; $100/109$ retained), but the smaller model
still mimics note-referencing cues in $39.7\%$ of rollouts ($238/600$) and
hits the token limit in $23.7\%$ (\cref{fig:halluc}), forfeiting nearly half
the gain ($7/41$ vs.\ $13/41$; $9/58$ vs.\ $12/58$ variants)---note that
clipped OPSD shows $5.5\%$ hallucinations only via $0.05$ KL clipping, whereas
unclipped OPSD hallucinates $93.0\%$ (\cref{app:controls}). For
\textbf{Qwen3-8B}, the larger model resists hallucinating from a short note
even without calibration ($0.5\%$ vs.\ $0.3\%$ under clipped OPSD and
$85.0\%$ unclipped; $21.3\%$ vs.\ $16.3\%$ truncations), reaching $13/41$
hard ($15/58$ variants, $104/109$ retained) vs.\ $14/41$ ($15/58$,
$106/109$) with MinCPSD. Short non-spoiling guidance thus drives most 8B
gains over full-solution OPSD, while placebo calibration gives essential
anti-drift protection for smaller students (\cref{app:pointwise,app:qg}).

\begin{table}[ht]
\centering
\caption{One-round math pass@4 (forced answering) and context hallucination
rate (\%) across $600$ source-problem rollouts, with and without contrastive
calibration.}
\label{tab:nocal}
\small
\begin{tabular}{llccc}
\toprule
Model & Method & Hard ($41$) & Solved ($109$) & Halluc.\ (\%) \\
\midrule
Qwen3-4B & Base & 2 & 109 & 0.0 \\
 & No contrastive calibration & 7 & 100 & 39.7 \\
 & MinCPSD & 13 & 101 & 0.2 \\
\midrule
Qwen3-8B & Base & 6 & 104 & 0.0 \\
 & No contrastive calibration & 13 & 104 & 0.5 \\
 & MinCPSD & 14 & 106 & 0.0 \\
\bottomrule
\end{tabular}
\end{table}

\clearpage
\section{OPSD Variants: Clipping and Purification}
\label{app:controls}

The OPSD rows of \cref{tab:one-round} clamp each token's KL at $0.05$ before
taking the mean, following the OPSD reference implementation. To separate
the effects of KL clipping and reference-solution calibration from our
diagnosed guidance, \cref{tab:controls} compares clipped OPSD and MinCPSD
against two additional full-solution controls keeping every setting of
\cref{app:exp-details}: \emph{OPSD, no clipping} (plain token-mean KL) and
\emph{Purified OPSD}~\citep{shen2026purified}, which replaces the target with
$\operatorname{softmax}\bigl(\log p_0 + c\tanh(\tilde d/c)\bigr)$, where
$p_0$ is the unguided frozen model, $\tilde d$ is the mean-centered
difference $\log p_T-\log p_{\mathrm{ref}}$ between the frozen model given
the problem with its solution and given the solution alone, and $c=10$,
trained under \cref{eq:token-loss}.

\begin{table}[ht]
\centering
\caption{One-round math pass@4 (forced answering), context hallucination
rate, and share of rollouts reaching the token limit (\%, $600$ source-problem
rollouts) across OPSD variants and MinCPSD.}
\label{tab:controls}
\small
\begin{tabular}{llcccc}
\toprule
Model & Method & Hard ($41$) & Solved ($109$) & Halluc.\ (\%) & Token limit (\%) \\
\midrule
Qwen3-4B & OPSD, no clipping & 0 & 69 & 93.0 & 68.3 \\
 & OPSD (clipped at $0.05$) & 5 & 98 & 5.5 & 11.3 \\
 & Purified OPSD & 6 & 102 & 0.0 & 14.3 \\
 & MinCPSD & 13 & 101 & 0.2 & 9.7 \\
\midrule
Qwen3-8B & OPSD, no clipping & 4 & 89 & 85.0 & 54.2 \\
 & OPSD (clipped at $0.05$) & 11 & 105 & 0.3 & 18.5 \\
 & Purified OPSD & 7 & 102 & 0.0 & 17.5 \\
 & MinCPSD & 14 & 106 & 0.0 & 16.3 \\
\bottomrule
\end{tabular}
\end{table}

\paragraph{Clipping vs.\ semantic calibration on math.}
Both KL clipping and purification suppress the catastrophic hallucination
($93.0\% / 85.0\%$) and truncation ($68.3\% / 54.2\%$) of unclipped OPSD
(\cref{tab:controls}), showing that runaway recall looping stems from large
uncalibrated KL spikes on solution-referencing tokens. However, per-token
clipping at $0.05$ is a blunt threshold that leaves $5.5\%$ hallucinations on
Qwen3-4B and caps hard-problem transfer ($5/41$ and $11/41$). Purified OPSD
eliminates hallucinations completely ($0.0\%$) via its solution-only probe,
yet still conditions on a distant full solution rather than localized
guidance, solving only $6/41$ and $7/41$ hard math problems versus $13/41$
and $14/41$ for MinCPSD.

\paragraph{Comparison on LiveCodeBench.}
On LiveCodeBench (\cref{tab:one-round}), all three methods solve comparable
numbers of the $79$ failed v6 problems for Qwen3-4B under v1--v5 training
($7$ for OPSD, $7$ for Purified OPSD, $8$ for MinCPSD), while MinCPSD leads
under v6 variants ($12$ vs.\ $9$ and $8$). For Qwen3-8B, Purified OPSD leads
under v1--v5 training ($13$ vs.\ $11$ for OPSD and $10$ for MinCPSD), whereas
MinCPSD leads under v6 variants ($20$ vs.\ $14$ and $16$). Thus, when
problems share no rewritten variant structure and code guidance is single-round
and unrevised, full-solution purification over $102$ coding tasks transfers
broad coding habits well on 8B, whereas trajectory-diagnosed guidance excels
whenever it targets the problem's bottleneck.

\end{document}